\documentclass[conference]{IEEEtran}

\usepackage{xcolor}
\usepackage{graphicx}
\usepackage{amsmath}
\usepackage{amssymb}
\usepackage{amsfonts}
\usepackage{booktabs}
\usepackage{subcaption}

\title{Adaptive Token Allocation for Long Video Understanding}

\author{
    \IEEEauthorblockN{
        Joseph Huang,
        Yuning Huang,
        Fengqing Zhu
    }
    \IEEEauthorblockA{
        School of Electrical and Computer Engineering\\
        Purdue University\\
        West Lafayette, Indiana, USA\\
        \{jjhuang, huan1781, zhu0\}@purdue.edu
    }
}

\begin{document}

\maketitle

\begin{abstract}
Large vision-language models (VLMs) are increasingly applied to long-video question answering, but inference remains constrained by visual-token cost. Existing methods largely address this challenge through frame selection, choosing which frames to include at a fixed resolution. However, this allocates an equal token budget to every selected frame, even though some frames need high resolution to be useful while others contribute just as well at low resolution. We instead formulate long-video understanding as a token-allocation problem: given a global token budget, assign each candidate frame a token count drawn from a discrete set of levels, where zero tokens means exclusion and higher counts correspond to higher-resolution encoding. Building on a greedy submodular relevance-coverage objective, we generalize its binary, fixed-resolution inclusion to multi-level token allocation: each greedy step applies the resolution upgrade with the largest marginal gain per token, jointly determining which frames to include and at what resolution under a token budget. We further make the relevance–coverage trade-off question-adaptive, using a training-free estimate of how question evidence is distributed across frames and how diverse the video is to set the relevance and coverage weights per question/video pair. Across question types, we find that token–accuracy behavior, and thus the best allocation, varies systematically, which our adaptive weighting is designed to optimize.


\end{abstract}

 \section{Introduction}
\label{sec:intro}

Video question answering using vision--language models (VLMs) asks a model to answer natural-language questions about the content of a video, and has become a central testbed for multimodal reasoning: answering correctly may require locating a fleeting event, tracking objects or people across time, or summarizing activity spread over many minutes of footage. VLMs now achieve strong results on this task by encoding sampled video frames into visual tokens and reasoning over them jointly with the question. Inference cost, however, scales directly with the number of visual tokens supplied to the model, and that number grows with both the number of frames and the resolution at which each frame is encoded. For long videos spanning thousands of frames, encoding the full input is infeasible, so the visual signal must be aggressively compressed before it reaches the VLM.

\begin{figure}[t]
    \includegraphics[width=0.5\textwidth]{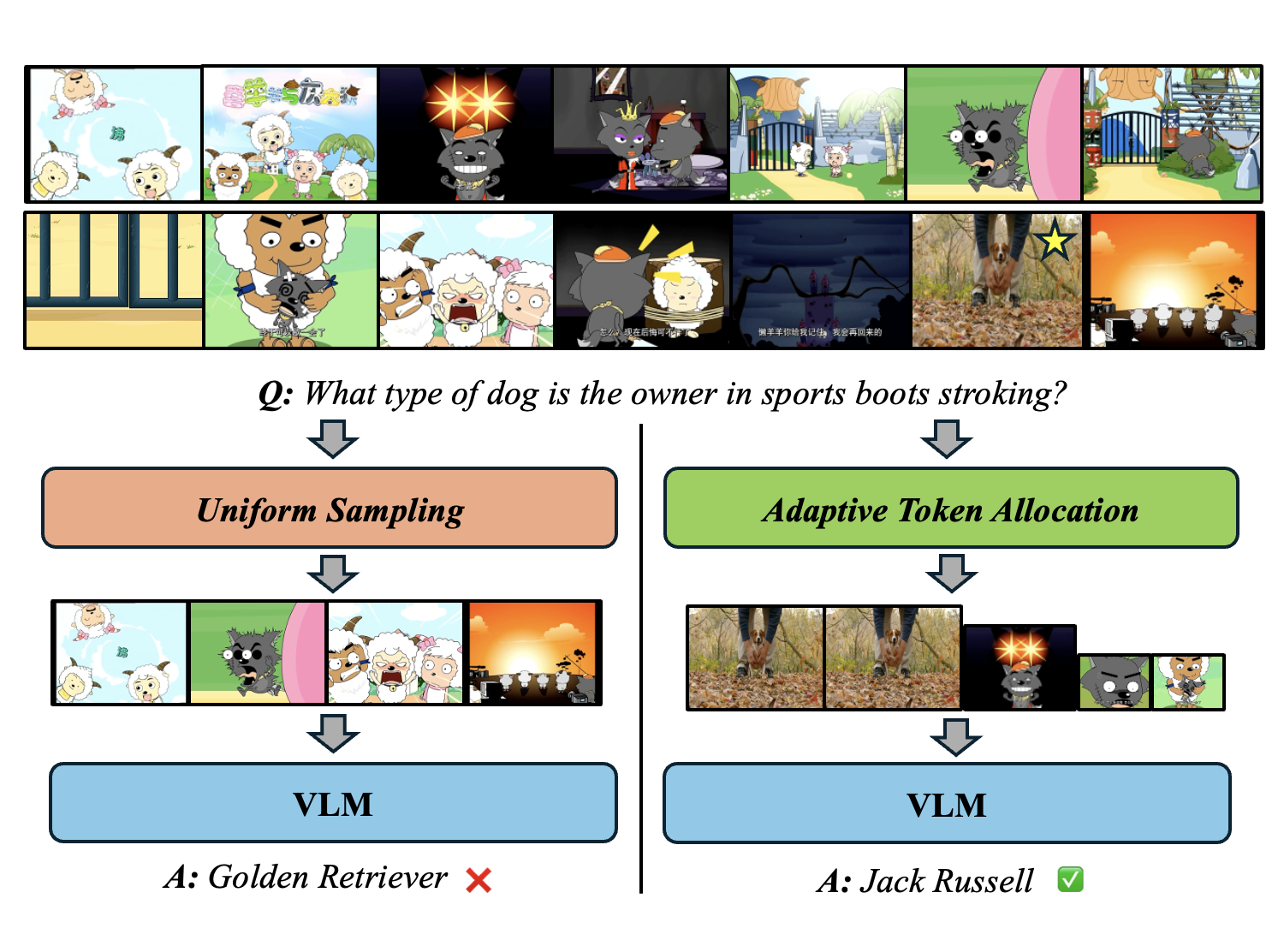}
  \caption{The example above shows an example of a long video from MLVU~\cite{mlvu_zhou2025} where the question depends on a few important frames (indicated by the yellow star). Uniform frame selection finds irrelevant frames which cause the VLM to incorrectly answer the question while our method allocates the majority of the tokens to the most important frame, allowing the VLM to answer the question correctly.}
  \label{fig:placeholder}
\end{figure}

One of the most prominent strategies for reducing visual-token cost is frame selection~\cite{AKS_tang2025, BOLT_Liu2025, frame-voyager_yu2025, SeViLA_yu2023}. In this setting, a video is first reduced to a subset of $K$ frames, and each selected frame is encoded using a fixed visual resolution. Prior work has explored numerous frame-selection strategies, including relevance-based retrieval~\cite{SeViLA_yu2023, AKS_tang2025, Q-frame_zhang2025}, diversity-aware sampling~\cite{mdp3_sun2025, adard_zhang2025}, coverage objectives~\cite{floc_cho2025}, and learned importance estimation~\cite{frame-voyager_yu2025, mllm_hu2025}. While these methods differ in how frames are ranked or selected, they share a common assumption: every selected frame receives the same token allocation.

We argue that long-video understanding is better viewed as a token allocation problem than a frame selection problem. The decision is not only which frames to include, but how a finite token budget should be distributed across them, because a frame's information value is continuous rather than binary. A frame holding the key evidence for a question may need a high-resolution encoding to resolve the detail required to answer it, whereas a frame that only establishes context (the setting, or the approximate time at which an event occurs) can be encoded at low resolution and still contribute useful information at a small fraction of the token cost. Fixed-resolution selection cannot express this distinction: it must either pay full price for a context frame or discard it outright. Distributing tokens in proportion to each frame's marginal contribution is similar to the resource-allocation problem studied by rate--distortion theory, in which a limited bit budget is spread to minimize reconstruction error; here the budget is visual tokens and the quantity to preserve is answer-relevant information. Under this view, conventional frame selection is simply the special case in which every retained frame receives an identical allocation.

\begin{figure}[t]
    \includegraphics[width=0.5\textwidth]{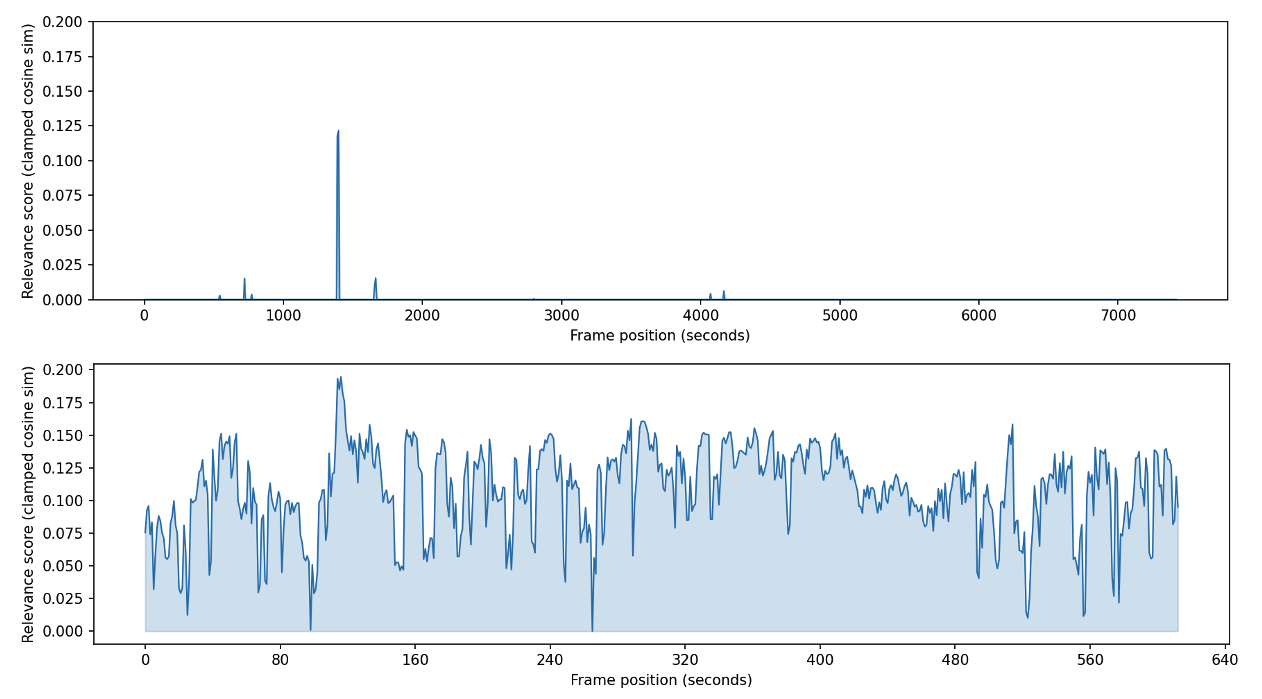}
  \caption{\textbf{Localized questions produce sharper relevance peaks than coverage-heavy questions.} Frame-wise SigLIP~\cite{siglip_zhai2023} relevance scores (cosine similarity between the question and frame embeddings) for a Needle question (top) and a Plot Q/A question (bottom). The Needle question exhibits a highly concentrated relevance distribution, whereas the Plot Q/A question spreads relevance across a much larger portion of the video, indicating the need for broader temporal coverage.}
  \label{fig:question_difficulty}
\end{figure}

Furthermore, the optimal allocation strategy depends strongly on the question being asked. Needle-in-a-haystack questions, such as determining the color of a backpack briefly visible in a long video, often depend on a small number of localized events and can achieve near-maximum accuracy with high-resolution encoding of a few highly relevant frames. In contrast, egocentric, procedural, or summarization-style questions, such as describing how a meal was prepared over the course of a video, typically benefit from broader temporal coverage, where many frames contribute partial evidence. This difference in coverage need can be visualized in Figure~\ref{fig:question_difficulty}. These observations suggest that both the level of detail assigned per frame and the balance between relevance and coverage should adapt to the information requirements of the query.

We formalize this as a discrete token allocation problem. A VLM encodes each frame into a grid of visual tokens whose size grows with the frame's resolution, so allocating tokens to a frame amounts to choosing its encoding resolution; we expose this as a discrete set of levels, with the lowest level corresponding to zero tokens (equivalent excluding the frame). Given a global token budget $B$ over $N$ candidate frames, a gain-per-token greedy algorithm jointly decides which frames to include and at what resolution, scoring each one-level upgrade by its marginal relevance--coverage gain per additional token, and a continuous, training-free rule sets the trade-off per question from the concentration of query relevance and the visual diversity of the video. Conventional frame selection is the two-level restriction of this formulation, in which a frame is either encoded at a single fixed resolution or dropped.

Our contributions are as follows: \textbf{(1) Token allocation formulation:} we recast long-video understanding as discrete token allocation over frames and resolution levels, recovering fixed-resolution frame selection as the uniform-allocation special case. \textbf{(2) Gain-per-token greedy optimization:} we propose a greedy algorithm that jointly optimizes frame inclusion and per-frame resolution under a monotone submodular relevance--coverage objective, scoring each resolution upgrade by its marginal gain per token. \textbf{(3) Difficulty-driven relevance--coverage weighting:} we propose a training-free mechanism that adapts $(\alpha, \beta)$ per question from the Participation Ratio~\cite{pr_beugeling2015} of the relevance distribution and the video's visual diversity, replacing discrete preset selection with a continuous, difficulty-driven rule.

\section{Background and Related Work}
\label{sec:related}

\subsection{Long-Video Understanding Benchmarks}

Recent benchmarks have highlighted the challenges of long-video understanding for vision-language models (VLMs), particularly under limited visual-token budgets. Among these, MLVU~\cite{mlvu_zhou2025} is especially relevant to our work because it provides a structured taxonomy of seven question categories: Needle, Plot QA, Egocentric, Count, Order, Anomaly, and Topic. These categories exhibit substantially different information requirements and temporal reasoning characteristics. For example, Needle questions often depend on a small number of highly localized events, whereas Topic and Egocentric questions require broad temporal coverage across extended portions of the video. This diversity makes MLVU a natural benchmark for studying how visual-token budgets should be allocated across different question types.

We additionally evaluate on LongVideoBench~\cite{longvideobench_wu2024}, which provides a complementary testbed for long-form video reasoning. Other widely used video question answer benchmarks include MVBench~\cite{mvbench_li2024}, EgoSchema~\cite{egoschema_mangalam2023}, and NExT-QA~\cite{nextqa_xiao2021}. We do not evaluate on these because MVBench and NExT-QA target short clips where token-budget pressure is minimal, and EgoSchema, though long-form, lacks the per-category question taxonomy our adaptive-allocation analysis requires.

\subsection{Frame Selection for Long-Video VLMs}

A common strategy for reducing the computational cost of long-video VLM understanding is frame selection. Given a video, these methods select a subset of frames that are subsequently encoded and processed by the VLM. The simplest approach is uniform temporal sampling, which provides broad coverage but is agnostic to both video content and the user query.

More advanced methods incorporate question awareness or learned importance estimation. Adaptive Keyframe Sampling (AKS)~\cite{AKS_tang2025} combines prompt relevance and coverage objectives to identify informative frames under a fixed frame budget. Training-based approaches such as Frame-Voyager~\cite{frame-voyager_yu2025}, as well as training-free methods such as BOLT~\cite{BOLT_Liu2025} and Q-Frame~\cite{Q-frame_zhang2025}, learn or estimate frame importance to improve downstream reasoning performance. Q-Frame in particular, also adapts resolution per frame, but selects frames and assigns resolutions through a learned query-aware scoring pipeline without an explicit budget objective. We differ in formulation rather than only in mechanism: we cast inclusion and resolution jointly as budgeted maximization of a single monotone submodular relevance--coverage objective, optimized by a gain-per-token greedy algorithm. 

Adaptive Greedy Frame Selection~\cite{greedy_huang2026} formulates frame selection as a submodular optimization problem balancing SigLIP-based query relevance and DINOv2-based semantic coverage under a fixed frame budget, and introduces a question-adaptive routing mechanism that selects different relevance--coverage trade-offs depending on the predicted question type. We build directly on this framework, adopting its relevance--coverage objective and extending it in two directions: from binary frame inclusion to multi-level token allocation, and from discrete preset-based weight selection to a continuous, difficulty-driven adaptation of $(\alpha, \beta)$.

\subsection{Rate-Distortion Theory and Adaptive Resource Allocation}

Our analysis is informed by classical rate-distortion (RD) theory~\cite{coding_shannon1959, entropy_cover1991}, which studies the trade-off between coding rate and reconstruction fidelity. Given a distortion level $D$, the rate-distortion function $R(D)$ characterizes the minimum number of bits required to achieve distortion no greater than $D$.

Although long-video question answering differs from traditional source coding, the same underlying principle applies: limited representational resources must be allocated to maximize task performance. In our setting, visual tokens play the role of coding rate, while accuracy loss corresponds to distortion. Different questions exhibit different token--accuracy curves, analogous to different rate-distortion functions. Questions that can be answered from a small number of salient frames saturate quickly with additional tokens, whereas questions requiring broad temporal context benefit from larger allocations.

This perspective motivates our approach in two ways. First, since different questions exhibit different token--accuracy curves, a fixed-resolution frame selection policy may be highly suboptimal: multi-level token allocation allows per-frame resolution to be adapted according to marginal gain. Second, the shape of the token--accuracy curve reflects the underlying evidence distribution: questions with peaked relevance distributions favor high-resolution encoding of a few relevant frames, while diffuse distributions favor broader coverage. This observation directly motivates adapting the relevance--coverage weights $(\alpha, \beta)$ to the estimated evidence distribution of each question, rather than applying a fixed trade-off globally.
\section{Method}
\label{sec:method}

We propose a token allocation framework for efficient long-video understanding. Existing approaches typically formulate video understanding as a frame selection problem: a subset of frames is selected and each selected frame is encoded at a fixed resolution. While effective, this formulation assumes that every selected frame consumes the same number of visual tokens. In practice, however, different frames contribute differently to answering a question. Some frames contain critical evidence and benefit from high-resolution encoding, while others provide only coarse contextual information.

To address this limitation, we reformulate long-video understanding as a budgeted token allocation problem. Given a fixed visual-token budget, our goal is to determine which frames to include and how many tokens to allocate to each frame. The resulting formulation generalizes standard frame selection and enables adaptive allocation of representational capacity across the video.

We first construct multi-resolution visual representations for all candidate frames. Given a question, we estimate frame relevance using SigLIP embeddings and semantic coverage using DINOv2 features. A greedy token allocation algorithm then iteratively assigns tokens to frames according to their expected gain per token until the available budget is exhausted. Finally, we introduce an adaptive weighting mechanism that sets the relevance--coverage trade-off $(\alpha, \beta)$ from two complementary signals: the concentration of query relevance across frames and the intrinsic visual
diversity of the video.

\subsection{Token Allocation Formulation}

Let $v$ denote a video represented by $N$ candidate frames sampled at 1 FPS, and let $q$ denote a natural language question posed about the video. We encode $q$ using a SigLIP~\cite{siglip_zhai2023} text encoder to obtain a query embedding $\mathbf{t} \in \mathbb{R}^d$.

Existing approaches to video question answering typically treat frame selection as a binary decision. This formulation is unnecessarily rigid, as a frame that is marginally relevant to the query does not need to consume the same token budget as a highly relevant frame. Motivated by this observation, we introduce a token allocation framework that replaces the binary selection decision with a continuous quality--cost trade-off.

Concretely, we define a discrete set of $L$ allocation levels
$$
\mathcal{C} = \{c_0, c_1, \ldots, c_{L-1}\}, \qquad 0 = c_0 < c_1 < \cdots < c_{L-1},
$$
where each level $c_\ell$ corresponds to a target image resolution at which a frame may be encoded, and directly determines the number of visual tokens produced when that frame is processed by the downstream vision-language model (VLM). The zero level $c_0 = 0$ corresponds to excluding a frame entirely, recovering the standard binary selection case as a special instance. Higher levels encode the frame at progressively finer resolutions, enabling more detailed visual representations at greater token cost. In our experiments we use $\mathcal{C} = \{0, 128, 256, 512\}$, giving four allocation levels including exclusion.

We assign each frame $i \in \{1,\ldots,N\}$ an allocation level $k_i \in \{0, \ldots, L-1\}$, and collect these into an allocation vector $\mathbf{k} = (k_1, \ldots, k_N) \in \{0,\ldots,L-1\}^N$. The total token cost of an allocation is then
$$
R(\mathbf{k}) = \sum_{i=1}^{N} c_{k_i}
$$ where $c_{k_i}$ is the token cost associated with allocation level $k_i.$
Given a token budget $B$ imposed by the context window of the VLM, we seek the allocation that maximizes a quality objective $F(\mathbf{k})$ subject to the budget constraint:
$$
\max_{\mathbf{k}}\; F(\mathbf{k}) \qquad \text{s.t.} \qquad R(\mathbf{k}) \leq B.
$$

This formulation strictly generalizes conventional frame selection. Setting $L = 2$ with $\mathcal{C} = \{0, c_1\}$ reduces each frame to a binary keep/discard decision. Further setting $B = K \times c_1$, where $c_1$ is the per-frame token cost and K is the number of retained frames, recovers the standard problem of selecting at most K uniformly-encoded frames.

\subsection{Allocation Objective}

The objective $F(\mathbf{k})$ must balance two complementary tasks. First, allocated frames should be relevant to the query; tokens spent on semantically distant frames are wasted. Second, the allocation should provide broad coverage of the video's semantic content, ensuring that temporally distributed evidence is not missed. We formalize these criteria as a weighted sum,
$$
F(\mathbf{k}) = \alpha\,\mathrm{Rel}(\mathbf{k}) + \beta\,\mathrm{Cov}(\mathbf{k}),
$$
where $\alpha \geq 0$ and $\beta \geq 0$ govern the relevance--coverage trade-off. The question-adaptive mechanism for setting $(\alpha, \beta)$ per query is described in Section~\ref{subsec:adaptive_weights}. The two terms are defined below.

\paragraph{Question Relevance.}
The relevance term rewards allocations that devote tokens to frames whose visual content is well-aligned with the query embedding:
$$
\mathrm{Rel}(\mathbf{k}) = \sum_{i=1}^{N} \max\!\left(\mathbf{v}_i^{(k_i)} \cdot \mathbf{t},\; 0\right),
$$
where $\mathbf{v}_i^{(k_i)} \in \mathbb{R}^d$ is the SigLIP visual embedding of frame $i$ encoded at resolution level $k_i$. The ReLU truncation discards frames with negative similarity, preventing weakly anti-correlated frames from penalizing the objective. Crucially, the embedding $\mathbf{v}_i^{(k_i)}$ is resolution-dependent: frames encoded at higher levels capture finer visual detail and therefore yield more discriminative embeddings, producing more accurate relevance estimates. Higher levels thus yield progressively more reliable relevance estimates, with the largest improvement at the first nonzero level and diminishing gains thereafter.

\paragraph{Semantic Coverage.}
Relevance alone is insufficient: a greedy relevance maximizer would allocate all tokens to a small cluster of visually similar, query-relevant frames, ignoring the rest of the video. To counteract this, we include a submodular coverage term based on the facility location objective. Let $S(\mathbf{k}) = \{i \mid k_i > 0\}$ denote the set of allocated (non-excluded) frames. We define
$$
\mathrm{Cov}(\mathbf{k}) = \sum_{j=1}^{N} \max_{i \in S(\mathbf{k})}\; \mathrm{sim}\!\left(\mathbf{d}_i^{(k_i)},\, \mathbf{d}_j^{(L-1)}\right),
$$
where $\mathbf{d}_i^{(\ell)}$ is the DINOv2 content descriptor of frame $i$ at level $\ell$, and $\mathrm{sim}(\cdot, \cdot)$ denotes cosine similarity. Every frame $j$ in the video contributes to the objective through the most similar allocated frame; the overall score therefore measures how well the selected frames collectively proxy the full video. Comparing allocated frames against the highest-resolution descriptors $\mathbf{d}_j^{(L-1)}$ provides the most reliable reference signal for coverage assessment. The facility location functional is known to be monotone submodular, a property we exploit in the greedy optimization described next.

\subsection{Greedy Token Allocation}

The joint optimization of $F$ over the integer allocation space $\{0,\ldots,L-1\}^N$ is NP-hard in general. However, because $F$ is a non-negative linear combination of a modular term ($\mathrm{Rel}$) and a submodular term ($\mathrm{Cov}$), the combined objective is itself submodular. Greedy maximization of a monotone submodular function subject to a knapsack constraint yields a $(1 - 1/e)$-approximation, providing a strong theoretical justification for the approach.

We initialize all frames at the zero level, $k_i = 0$ for all $i$, and iteratively apply the most cost-efficient upgrade. At each step, we evaluate every feasible one-level upgrade $k_i \to k_i + 1$ (i.e., those for which $c_{k_i+1} - c_{k_i} \leq B_{\mathrm{rem}}$, where $B_{\mathrm{rem}}$ is the remaining budget) and compute its marginal gain per token:
$$
G(i) = \frac{\Delta F(i)}{\Delta c(i)}, \qquad \Delta c(i) = c_{k_i+1} - c_{k_i},
$$
where
$$
\Delta F(i) = \alpha\,\Delta\mathrm{Rel}(i) + \beta\,\Delta\mathrm{Cov}(i)
$$
is the change in objective value resulting from upgrading frame $i$ by one level. The upgrade with the highest gain-per-token ratio is applied, the remaining budget is decremented by $\Delta c(i)$, and the process repeats. Iteration terminates when no feasible upgrade remains or the budget is exhausted. The per-step complexity is $O(N)$ for the relevance term and $O(N^2)$ for the coverage term; the latter can be reduced with approximate nearest-neighbor methods for large $N$.

Each one-level upgrade increases the resolution at which a frame is encoded, refining its relevance and coverage descriptors and thus its contribution to $F$. We assume these per-frame contributions exhibit diminishing returns in resolution, successive upgrades yield progressively smaller marginal gains, under which $F$ is monotone DR-submodular over the allocation lattice, and the gain-per-token greedy algorithm for knapsack-constrained DR-submodular maximization~\cite{budgeted_khuller1999, maximizing_soma2016} applies. This assumption holds exactly in the modular relaxation where the relevance contribution of a frame is fixed once it is included, and at $L = 2$ our procedure reduces to the binary submodular selector of AGFS~\cite{greedy_huang2026}, inheriting its $(1-1/e)$ guarantee.

\subsection{Question-Adaptive Weighting}
\label{subsec:adaptive_weights}

The need to favor relevance or coverage arises from two distinct and largely independent sources. The first is a property of the query: a question targeting a localized event (e.g., a needle query) has its evidence concentrated in a few frames, so tokens are best directed toward the most query-aligned frames; a question requiring reasoning over the full temporal extent (e.g., a summarization query) has its evidence spread out, so broad coverage matters more. The second is a property of the video itself: a visually repetitive video contains little distinct content to cover, so coverage offers limited benefit regardless of the question, whereas a visually diverse video rewards spreading tokens across dissimilar segments. A single scalar derived from the query alone cannot capture both effects. We therefore drive the relevance weight $\alpha$ from the concentration of query relevance and the coverage weight $\beta$ from the intrinsic visual diversity of the video.

\subsubsection{Relevance weight from query concentration.}

As before, we compute a lightweight per-frame relevance score from thumbnail-resolution SigLIP embeddings, $$r_i = \max\!\left(\mathbf{v}_i \cdot \mathbf{t},\; 0\right), $$ and summarize its concentration with the Participation Ratio~\cite{pr_beugeling2015} (an idea borrowed from physics) $$ \mathrm{PR}(q, v) = \frac{\bigl(\sum_i r_i\bigr)^2}{\sum_i r_i^2} \in [1, N].$$ $\mathrm{PR}\to 1$ when evidence is localized to a single frame and $\mathrm{PR}=N$ when relevance is uniform. We map it to a scale-free concentration index $$\overline{\mathrm{PR}} = \mathrm{clip}\!\left(\frac{\mathrm{PR}(q,v) - 1}{N - 1},\; 0,\; 1\right) \in [0,1],$$ so that $\overline{\mathrm{PR}} \approx 0$ for needle-type queries and $\overline{\mathrm{PR}} \approx 1$ for diffuse, topic-level queries. The un-normalized relevance weight interpolates linearly between two endpoints, $$\alpha = \alpha_{\mathrm{needle}} + (\alpha_{\mathrm{topic}} - \alpha_{\mathrm{needle}})\,\overline{\mathrm{PR}},$$ where $\alpha_{\mathrm{needle}}$ and $\alpha_{\mathrm{topic}}$ are the target relevance weights at the concentrated and diffuse extremes. Setting $\alpha_{\mathrm{needle}} > \alpha_{\mathrm{topic}}$ makes localized queries relevance-heavy and diffuse queries comparatively relevance-light. Empirically, $\overline{\mathrm{PR}}$ is small for Needle questions and large for Topic and Egocentric questions, matching their known evidence requirements.

\subsubsection{Coverage weight from video diversity.}
The coverage weight is governed by how much distinct visual content the video contains, independent of the query. Let $\hat{\mathbf{d}}_i = \mathbf{d}_i / \|\mathbf{d}_i\|$ be the $\ell_2$-normalized DINOv2 descriptor of frame $i$, computed from the same thumbnail-resolution features used above. We measure visual diversity as $$ D(v) = 1 - \Bigl\| \tfrac{1}{N}\sum_{i=1}^{N} \hat{\mathbf{d}}_i \Bigr\|^2 \in[0,1].$$ $D$ is the complement of the squared length of the mean descriptor: when all frames are visually identical the normalized descriptors coincide, the mean is a unit vector, and $D = 0$; when frames are mutually dissimilar the mean shrinks toward the origin and $D \to 1$. Expanding the squared norm gives $\|\tfrac{1}{N}\sum_i \hat{\mathbf{d}}_i\|^2 = \tfrac{1}{N^2}\sum_{i,j} \hat{\mathbf{d}}_i \cdot \hat{\mathbf{d}}_j$, the average pairwise cosine similarity across the video, so $D$ is one minus this average and is large exactly when frames are visually dissimilar. The un-normalized coverage weight interpolates between a low and high setting, $$ \beta = \beta_{\mathrm{low}} + (\beta_{\mathrm{high}} - \beta_{\mathrm{low}})\, D(v), $$ with $\beta_{\mathrm{high}} > \beta_{\mathrm{low}}$ so that visually diverse videos receive more coverage weight.
\section{Experiments}
\label{sec:experiments}

We evaluate whether long video understanding should spend a fixed token budget by selecting frames at a single resolution or by allocating tokens across frames and resolution levels. Our experiments address two questions, each mapped to a dedicated result: (i)~at matched token cost, does multi-level token allocation trace a better token--accuracy frontier than fixed-resolution frame selection, including the selector of~\cite{greedy_huang2026} that our method generalizes (Sec.~\ref{sec:exp:main}); and (ii)~does training-free question-adaptive weighting improve over the best fixed relevance--coverage trade-off, and does it do so through the signals it was designed to use (Sec.~\ref{sec:exp:adaptive})

\subsection{Experimental Setup}
\label{sec:exp:setup}

\begin{table*}[t]
\centering
\caption{\textbf{Token allocation vs.\ frame selection at matched token cost.} Accuracy (\%) at three representative budgets ($R_{\text{lo}}:\text{1,280 tokens}/R_{\text{mid}}:\text{6,400 tokens}/R_{\text{hi}}:\text{14,080 tokens}$). All methods compared at matched total token cost $R$. AGFS~\cite{greedy_huang2026} is our method at $L\!=\!2$; the \textbf{Exp~1$-$AGFS} row isolates multi-level allocation.}
\label{tab:main}
\small
\begin{tabular*}{\linewidth}{@{\extracolsep{\fill}} l ccc ccc ccc ccc @{}}
\toprule
 & \multicolumn{6}{c}{MLVU} & \multicolumn{6}{c}{LongVideoBench} \\
\cmidrule(lr){2-7} \cmidrule(lr){8-13}
 & \multicolumn{3}{c}{Qwen2-VL} & \multicolumn{3}{c}{Qwen3-VL} & \multicolumn{3}{c}{Qwen2-VL} & \multicolumn{3}{c}{Qwen3-VL} \\
\cmidrule(lr){2-4} \cmidrule(lr){5-7} \cmidrule(lr){8-10} \cmidrule(lr){11-13}
Method & $R_{\text{lo}}$ & $R_{\text{mid}}$ & $R_{\text{hi}}$ & $R_{\text{lo}}$ & $R_{\text{mid}}$ & $R_{\text{hi}}$ & $R_{\text{lo}}$ & $R_{\text{mid}}$ & $R_{\text{hi}}$ & $R_{\text{lo}}$ & $R_{\text{mid}}$ & $R_{\text{hi}}$ \\
\midrule
Uniform & 54.2 & 60.9 & 64.9 & 52.5 & 64.4 & 72.3 & 55.5 & 60.2 & 60.8 & 55.7 & 63.9 & 66.5 \\
AKS~\cite{AKS_tang2025} & 55.3 & 63.5 & 66.2 & 54.2 & 66.8 & 72.1 & 54.4 & 61.0 & \textbf{61.1} & 55.9 & 63.7 & 67.1 \\
Q-Frame~\cite{Q-frame_zhang2025} & 62.2 & 64.6 & 66.5 & 62.9 & 70.0 & 72.0 & 56.9 & 60.3 & 60.2 & 62.2 & 66.1 & 68.1 \\
AGFS~\cite{greedy_huang2026} & 58.1 & \textbf{65.1} & \textbf{67.1} & 57.3 & 70.6 & 74.1 & 56.0 & \textbf{60.6} & 60.8 & 58.4 & 64.7 & 67.1 \\
\midrule
Token allocation\ (ours) & \textbf{62.8} & 64.5 & 64.3 & \textbf{66.4} & \textbf{73.8} & \textbf{74.7} & \textbf{57.2} & 59.5 & 60.2 & \textbf{64.6} & \textbf{67.6} & \textbf{68.9} \\
\;\;$\Delta$ vs.\ AGFS & +4.7 & -0.6 & -2.6 & +9.1 & +3.3 & +0.6 & +1.2 & -1.1 & -0.6 & +6.2 & +2.9 & +1.8 \\
\bottomrule
\end{tabular*}
\end{table*}

\paragraph{Benchmarks and backbones.}
We evaluate on MLVU~\cite{mlvu_zhou2025}, using its seven multiple-choice categories (topic reasoning, anomaly recognition, needle QA, ego reasoning, plot QA, action order, action count), and on LongVideoBench~\cite{longvideobench_wu2024} (LVB), for which we report macro accuracy over its category groups. We use two frozen open vision--language models as downstream readers, Qwen2-VL~\cite{qwen2_wang2024} and Qwen3-VL~\cite{qwen3_bai2025}, and reuse the same prompt and decoding protocol across all methods. Candidate frames are sampled at 1~FPS from the same pool and capped at $N\!\le\!1{,}000$ per video. These choices match the protocol of~\cite{greedy_huang2026} so that the frame-selection special case is evaluated identically to our generalization.


\begin{figure*}[t]
    \centering
    \begin{subfigure}[t]{0.49\linewidth}
        \centering
        \includegraphics[width=\linewidth]{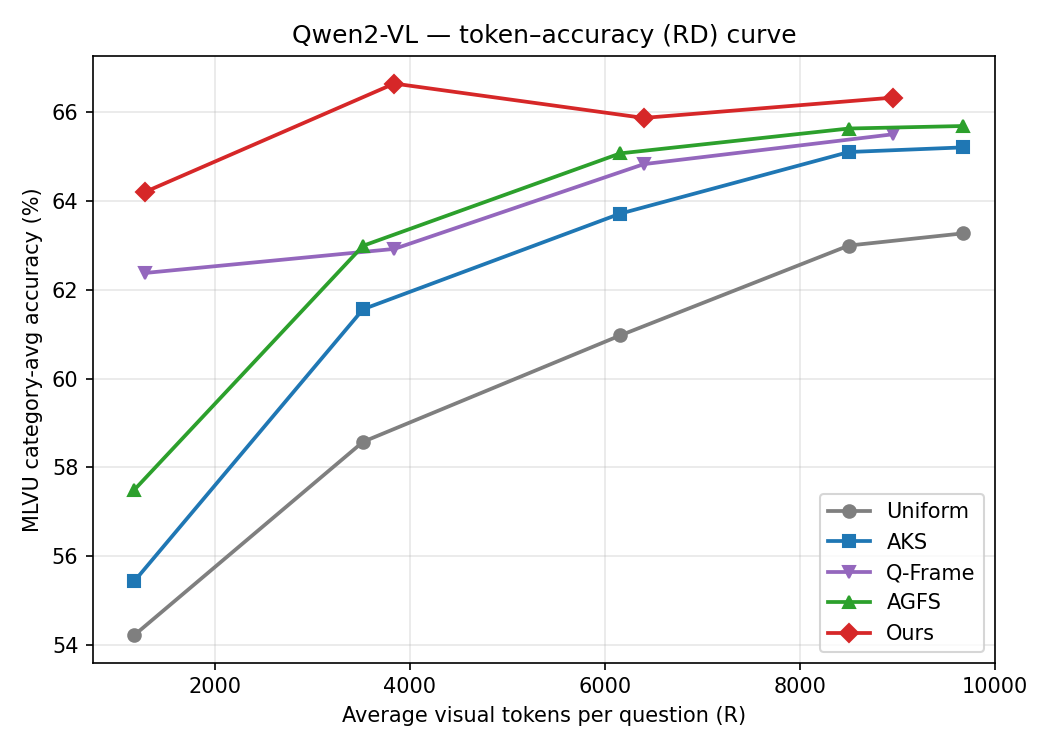}
        \caption{Qwen2-VL.}
        \label{fig:mlvu_qwen2}
    \end{subfigure}
    \hfill
    \begin{subfigure}[t]{0.49\linewidth}
        \centering
        \includegraphics[width=\linewidth]{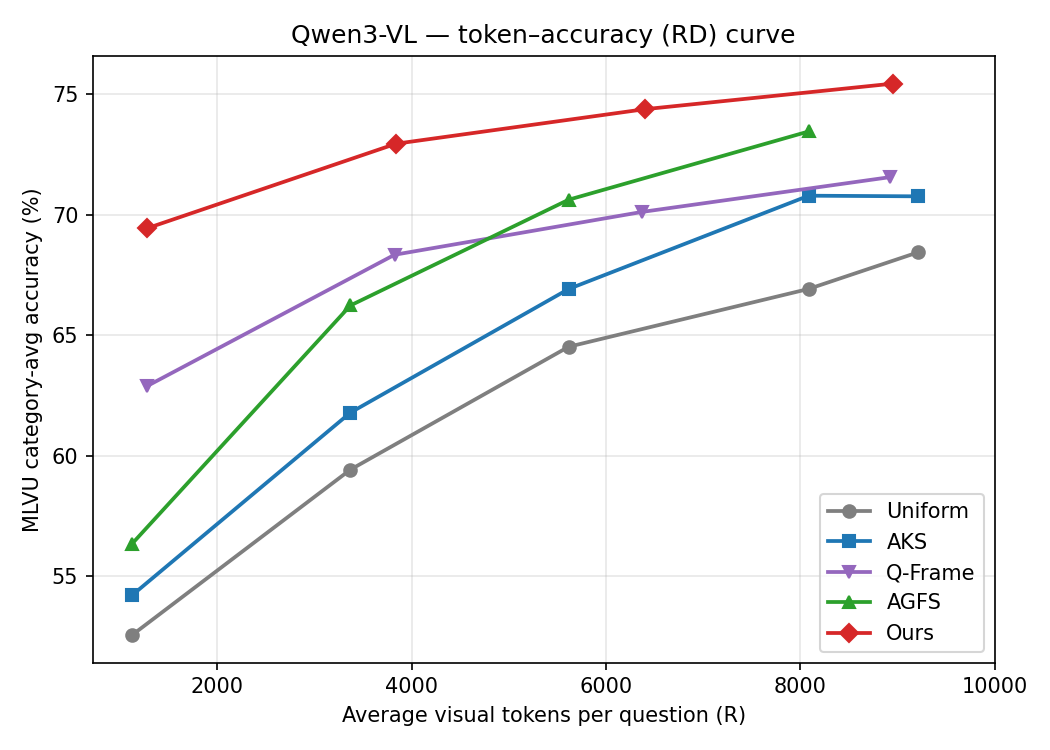}
        \caption{Qwen3-VL.}
        \label{fig:mlvu_qwen3}
    \end{subfigure}
    \caption{\textbf{Token--accuracy graphs under matched token cost.} Accuracy as a function of the total visual-token budget $R=\sum_i c_{k_i}$ for Uniform sampling, AKS~\cite{AKS_tang2025}, AGFS~\cite{greedy_huang2026}, Q-frame~\cite{Q-frame_zhang2025}, and our method, on MLVU with Qwen2-VL and Qwen3-VL. All methods are compared at matched total token cost: fixed-resolution baselines spend an equal allocation on each selected frame, while our method distributes the same budget across frames and resolution levels.}

    \label{fig:graph_results}
\end{figure*}

\paragraph{Allocation configuration.}
We use $L\!=\!4$ levels with $\mathcal{C}\!=\!\{0,128,256,512\}$ tokens/frame, realized through the backbone's image resizing. The nonzero levels each double the previous, so every one-level upgrade is an equal multiplicative step in token cost (matching the diminishing-returns view that motivates our formulation) and they span the backbone's usable range from exclusion to its high-fidelity regime. The four adaptive-weighting endpoints $\{\alpha_{\text{needle}},\alpha_{\text{topic}},\beta_{\text{low}},\beta_{\text{high}}\}$ parameterize two monotone linear interpolations, one per signal, and are thus the minimal set that defines them. They are fixed once on a held-out split and shared across both benchmarks and both backbones, with no per-dataset, per-category, or per-video tuning; since the greedy rule depends only on the ratio $\alpha/\beta$, their absolute scale is immaterial and only the relative spread carries any effect.

\paragraph{Matched-budget protocol.}
Because allocation produces variable per-frame token counts, every comparison is reported against total token cost $R=\sum_i c_{k_i}$ rather than frame count. Fixed-resolution baselines spend $r$ tokens on each of $K$ frames, so their cost lies on the grid $R=Kr$; for each target budget we choose the baseline's $(K,r)$ whose total cost equals our allocation's $R$ (we use $r$ from the baseline's native resolution and pick $K$ to match, refining $r$ when an exact match is impossible). All methods therefore consume the same number of visual tokens at every operating point, so any difference is attributable to how tokens are distributed across frames and resolutions, not to spending more of them. We sweep $R$ from $B_{\min}$ to $B_{\max}$ and summarize each curve using the accuracy at three representative budgets: tight ($R_{\text{lo}}$), medium ($R_{\text{mid}}$), and loose ($R_{\text{hi}}$), since frame and token selection matter most at tight budgets~\cite{AKS_tang2025}.

\paragraph{Baselines and method conditions.}
We compare against four references: Uniform sampling~\cite{llava_zhang2024}; AKS~\cite{AKS_tang2025}, a question-aware fixed-resolution selector; Q-Frame~\cite{Q-frame_zhang2025}, which performs query-aware selection with multi-resolution adaptation; and AGFS~\cite{greedy_huang2026}, the submodular relevance--coverage frame selector we build on. We separate our two contributions into two conditions: Exp~1 runs gain-per-token greedy allocation at fixed $(\alpha,\beta)$, isolating multi-level allocation (C1), and Exp~2 adds question-adaptive weighting, setting $\alpha$ from the SigLIP relevance Participation Ratio and $\beta$ from the DINOv2 diversity statistic of Sec.~\ref{sec:method}.

\subsection{Allocation vs.\ Selection}
\label{sec:exp:main}

Table~\ref{tab:main} presents the primary comparison. All methods are evaluated under the same token budget (R), reporting performance at the tight, medium, and loose operating points. Results are shown for both benchmarks and both backbone architectures.

Because token allocation is most valuable when only a fraction of the video can be observed, we expect the largest gains at the tight budget ($R_{\mathrm{lo}}$) and a shrinking advantage as the budget grows. As Table~\ref{tab:main} shows, at tight budgets the same total token budget buys substantially more accuracy when spread across resolution levels than when spent at a single resolution: Exp~1 improves over AGFS~\cite{greedy_huang2026} by $+4.7$ and $+9.1$ points on MLVU at $R_{\mathrm{lo}}$ for Qwen2-VL and Qwen3-VL. As the budget loosens, this advantage narrows and, on Qwen2-VL, reverses: at $R_{\mathrm{hi}}$ allocation is competitive with or slightly below fixed-resolution selection. This is expected behavior, not a failure of the formulation. The gain-per-token rule is myopic and cost-seeking, so it favors many cheap low-resolution upgrades; once the budget is ample, a fixed-resolution selector already observes enough frames at full fidelity, and the additional low-resolution frames the allocator buys add little and can inject mild noise. Allocation therefore helps precisely in the budget-constrained regime that motivates it.

\subsection{Question-Adaptive Weighting}
\label{sec:exp:adaptive}
Table ~\ref{tab:adaptive} isolates the contribution of each adaptive signal on MLVU, at matched average token cost $\bar{R}$ and fixed budget $B$, reported by category at the $R_{lo}$ operating point. We start from the fixed-weight baseline (Exp 1), in which $(\alpha, \beta)$ are held constant across questions. Because the greedy rule depends only on the ratio $\alpha/\beta$, isolating the adaptation of one weight requires holding the other at its fixed-baseline value: setting it to zero would instead delete a term, confounding signal adaptation with term ablation. We therefore report PR-$\alpha$ ($\alpha$ set per question from the Participation Ratio, $\beta$ held at its Exp 1 value), Div-$\beta$ ($\beta$ set per video from the diversity statistic, $\alpha$ held at its Exp 1 value), and Full adaptive (both). All rows share the same token budget, so differences isolate adaptive weighting rather than added tokens or computation.

The relevance-concentration signal is the primary driver of the gain. Adapting $\alpha$ alone via Participation Ratio sharply improves localized categories (Needle, Ego, Plot) but over-rotates toward relevance, harming coverage-reliant categories (Anomaly, Count) and lowering the average. Adapting $\beta$ alone via diversity changes little: visual diversity $D$ has limited dynamic range across MLVU videos, so it moves the operating point only slightly on its own. The two signals are not additively separable, however: because the greedy rule depends only on ratio of $\alpha/\beta$, the diversity signal acts as a modulator. In full adaptive, normalizing the PR-driven relevance weight against the diversity weight retains the localized gains while damping the over-correction seen with Participation Ratio alone, which is why the full adaptive method recovers the categories that $\alpha$-only degrades and yields the only net improvement. Figure ~\ref{fig:graph_results} shows the results of our full method and a few other notable frame selection methods applied at various budget points.

\begin{table}[t]
\centering
\caption{\textbf{Question-adaptive weighting on MLVU.} Accuracy (\%) per category at matched average token cost $\bar{R}$, fixed budget $B$. Rows decompose the weighting into its two signals; the $\Delta$ row is Full (Exp~2) $-$ Fixed (Exp~1). Categories: TR (topic), AR (anomaly), NQA (needle), ER (ego), PQA (plot), AO (order), AC (count). All results at the $R_{lo}$ budget.}
\label{tab:adaptive}
\scriptsize
\setlength{\tabcolsep}{3pt}
\begin{tabular*}{\linewidth}{@{\extracolsep{\fill}} l ccccccc c @{}}
\toprule
Weighting & TR & AR & NQA & ER & PQA & AO & AC & Avg \\
\midrule
\multicolumn{9}{@{}l}{\textit{Qwen2-VL}}\\
Fixed (Exp~1)            & 85.2 & 64.0 & 79.4 & 63.4 & 63.6 & 52.1 & 32.0 & 62.8 \\
\;PR-$\alpha$ ($\beta$ fixed)      & 80.6 & 53.0 & 85.6 & 67.6 & 68.8 & 49.4 & 23.3 & 61.2 \\
\;Div-$\beta$ ($\alpha$ fixed)     & 85.9 & 64.0 & 79.7 & 61.9 & 63.1 & 52.1 & 32.5 & 62.8 \\
\textbf{Full adaptive (ours)}     & 84.2 & 61.2 & 83.2 & 65.2 & 64.3 & 54.4 & 36.8 & \textbf{64.2} \\
\midrule
\multicolumn{9}{@{}l}{\textit{Qwen3-VL}}\\
Fixed (Exp~1)            & 88.2 & 76.5 & 74.1 & 58.2 & 66.2 & 64.9 & 36.4 & 66.4 \\
\;PR-$\alpha$ ($\beta$ fixed)      & 80.6 & 63.0 & 83.6 & 67.1 & 70.5 & 50.2 & 45.6 & 65.8 \\
\;Div-$\beta$ ($\alpha$ fixed)     & 88.2 & 76.5 & 74.4 & 57.7 & 65.9 & 64.1 & 35.9 & 66.1 \\
\textbf{Full adaptive (ours)}     & 83.7 & 70.5 & 84.0 & 65.2 & 73.1 & 62.2 & 47.3 & \textbf{69.4} \\
\bottomrule
\end{tabular*}
\end{table}

\subsection{Ablations}
\label{sec:exp:ablation}

\paragraph{Number of token levels.}
Table~\ref{tab:levels} sweeps $L$ at fixed average token cost $\bar{R}$. The $L\!=\!2$ column is exactly frame selection (each frame kept at one resolution or excluded), so the trend from $L\!=\!2$ to $L\!=\!5$ directly quantifies what multi-level allocation adds over binary selection at equal cost. We expect monotone improvement with diminishing returns as the level set saturates the backbone's useful resolution range.

\begin{table}[t]
\centering
\caption{\textbf{Effect of the number of token levels $L$.} MLVU category-average accuracy (\%) at fixed $\bar{R}$. $L\!=\!2$ is equivalent to frame selection.}
\label{tab:levels}
\small
\begin{tabular}{l cccc}
\toprule
 & $L{=}2$ & $L{=}3$ & $L{=}4$ & $L{=}5$ \\
\midrule
Qwen2-VL & 58.1 & 61.1 & \textbf{62.8} & 61.0 \\
Qwen3-VL & 57.3 & 64.1 & \textbf{66.4} & 66.3 \\
\bottomrule
\end{tabular}
\end{table}

\paragraph{Level set / token granularity.}
Holding $L\!=\!4$ fixed, Table~\ref{tab:levelset} compares level sets $\mathcal{C}$ (coarse $\{0,64,128,256\}$ vs.\ our default $\{0,128,256,512\}$ vs.\ fine $\{0,256,384,512\}$) to confirm the result is not an artifact of one particular resolution grid.
\begin{table}[t]
\centering
\caption{\textbf{Effect of the level set $\mathcal{C}$} at $L\!=\!4$, fixed $\bar{R}$ (MLVU category-average \%).}
\label{tab:levelset}
\small
\begin{tabular}{l ccc}
\toprule
 & coarse & default & fine \\
\midrule
Qwen2-VL & 61.0 & \textbf{62.8} & 61.4 \\
Qwen3-VL & 66.3 & \textbf{66.4} & 64.3 \\
\bottomrule
\end{tabular}
\end{table}

\section{Conclusion}
\label{sec:conclusion}
We revisited long-video understanding and formulated it as a visual-token allocation problem rather than frame selection. By distributing a fixed token budget across frames and resolution levels, our approach generalizes conventional frame selection and enables joint optimization of frame inclusion and fidelity. We introduced a gain-per-token greedy allocator and a training-free adaptive weighting scheme that adjusts the relevance–coverage trade-off based on the question and video characteristics. 

Experiments on MLVU and LongVideoBench with Qwen2-VL and Qwen3-VL show that multi-level allocation improves the token–accuracy trade-off most clearly in the tight-budget regime and on the stronger backbone (Qwen3-VL), where it dominates across budgets. Our per-category analysis further reveals substantial variation in token sensitivity across question types, explaining why a single allocation strategy is suboptimal and motivating adaptive relevance--coverage balancing. 

While we focus on the allocation problem under a fixed budget, the results suggest that different questions require different token budgets. Extending allocation with per-question budget adaptation is therefore a promising direction for future work.

\bibliographystyle{IEEEtran}
\bibliography{main}

\end{document}